\documentclass[12pt]{article}

\usepackage{newtxtext,newtxmath}

\usepackage{graphicx}

\usepackage[letterpaper,margin=1in]{geometry}

\makeatletter
\long\def\@makecaption#1#2{%
  \vskip\abovecaptionskip
  {\footnotesize #1: #2\par}%
  \vskip\belowcaptionskip}
\makeatother

\renewenvironment{abstract}
	{\quotation}
	{\endquotation}

\date{}

\makeatletter
\renewcommand{\fnum@figure}{\textbf{Figure \thefigure}}
\renewcommand{\fnum@table}{\textbf{Table \thetable}}
\makeatother

\usepackage{scicite}

\usepackage{url}

\def\scititle{
	More is different: Asymmetric kinematics unlocks scaling law of agile multi-legged locomotion
}
\title{\bfseries \boldmath \scititle}

\author{
	Jackson Habala$^{1}$,
    Chen Mo$^{2}$,
    Guijing Duan$^{2}$,
    Andrei Zamfiroiu$^{1}$,
    Xiyuan Wang$^{1}$,\and
    Sihan Wang$^{2}$,
    Yaohao Long$^{3}$,
    Shaoshu Su$^{4}$,
    Joseph Fleitz$^{1}$,
    Patrick Krueger$^{1}$,\and
    Malachi Walker$^{1}$,
    Killian Lekoubou$^{1}$,
    Elliott Regan$^{1}$,
    Pratyush Bhatt$^{1}$,\and
    Naheel Naeem$^{1}$,
    Juntao He$^{5}$,
    Chen Wang$^{4\ast}$,
	Di Luo$^{2\ast}$,
	Baxi Chong$^{1\ast}$
    \and
	\small$^{1}$Department of Mechanical Engineering, Pennsylvania State University, University Park, PA, USA.\and
	\small$^{2}$Department of Physics, Tsinghua University, Beijing, P.R. China.\and
    \small$^{3}$College of Software, Henan Agricultural University, Zhengzhou, P.R. China.\and
    \small$^{4}$Department of Computer Science and Engineering, University at Buffalo, Buffalo, NY, USA.\and
    \small$^{5}$Analog Devices, Inc., Boston, MA, USA.\and
	\small$^\ast$Corresponding authors. Email:  chenw@sairlab.org, diluo@tsinghua.edu.cn, baxi.chong@psu.edu
}

\begin{document} 

\maketitle

\begin{abstract} \bfseries \boldmath

Animals with six or more legs constitute much of terrestrial animal diversity, yet the pursuit of agility in robotics has largely focused on machines with two or four legs. The benefits of additional legs are commonly attributed to stability and robustness, leaving fundamental questions unresolved: Can additional legs make robots faster and more adaptable, and how do these benefits depend on environmental conditions? Here, we develop a physics-designed control framework integrating geometric and statistical mechanics to uncover controllers that emerge with increasing morphological complexity. We demonstrate that conventional control symmetries constrain the locomotor benefits of additional legs and that breaking these symmetries fundamentally changes how locomotion speed scales with leg number. On flat terrain, appropriately coordinating contralateral and ipsilateral asymmetries enables approximately linear growth in speed with leg number over the investigated range, with an 8-legged robot moving at more than double the speed of a 4-legged robot, whereas symmetric controllers exhibit diminishing returns. The optimal asymmetries are environment-dependent. Our framework regulates these asymmetries, allowing a hexapod to maintain or even exceed its flat-terrain speed across challenging environments, including shallow granular media, dense vegetation, and blown-in attic insulation. By comparison, both a simulation-trained reinforcement learning policy and conventional symmetric controllers degrade substantially on previously uncharacterized terrain. Coupling these physics principles with machine learning enables adaptive gait selection on unfamiliar terrain. These findings identify limb coordination as a key determinant of how morphological complexity translates into locomotor performance, establishing a predictive foundation for environment-specific co-design of robot morphology and control.
\end{abstract}

\noindent

\section*{Introduction}

Animals exhibit remarkably diverse body morphologies, including a broad range of limb numbers, from bipeds and quadrupeds to hexapods and myriapods~\cite{pierce2026legged}, all enabling effective locomotion across challenging terrains~\cite{dickinson2000animals}. 
Yet, this morphological diversity is largely absent in their robotic counterparts, with contemporary research on legged locomotion focusing predominantly on bipedal and quadrupedal systems~\cite{frey2026advances,ha2025learning}. What accounts for this disparity, and what functional opportunities might emerge from exploring a broader range of robot morphologies? From an engineering perspective, morphological diversity is not an objective in itself. Each added leg carries a price in weight, hardware, and computation~\cite{liu2026extreme}; we therefore argue that increased morphological complexity must be justified by quantifiable functional benefits.

While adding legs can intuitively improve stability and robustness through increased redundancy~\cite{chong2023multilegged}, similar benefits can often be achieved through advances in perception and control. Recent progress in academia and industry has demonstrated highly capable bipedal and quadrupedal locomotion using data-driven methods~\cite{margolis2024rapid,choi2023learning,li2025reinforcement} and model-based control algorithms~\cite{grandia2023perceptive,dantec2022whole}. These successes suggest that stability and robustness alone may provide insufficient justification for the increased design and control complexity associated with additional legs. In developing robots with many legs, we must quantify functional benefits that emerge from increased morphological complexity, rather than simply replicating those already achievable in systems with few legs. We therefore consider two potential functional benefits of additional legs: 1) increased locomotion speed on flat, noise-free terrain; and 2) enhanced locomotor adaptability across diverse and challenging environments.

For 1), although larger or longer robots may be expected to achieve higher absolute speeds, it remains unclear whether additional legs provide an intrinsic speed advantage. For example, can an 8-legged robot move twice as fast as a quadruped? Biological multi-legged locomotors suggest that high leg numbers need not come at the expense of agility: house centipedes achieve high speeds relative to their body length (up to 10--20 body lengths per second)~\cite{manton1952evolution}. In contrast, most existing centipede-like robots advance only about 0.1--0.25 body lengths per gait cycle~\cite{he2025probabilistic}, whereas conventional quadrupedal robots can reach 3.9~m/s~\cite{margolis2024rapid}. This disparity raises a fundamental question: does the limited speed of existing multi-legged robots reflect an intrinsic physical limitation, or does it arise from our limited understanding of how to coordinate additional legs?

For 2), despite remarkable advances in adaptive robotic locomotion, achieving effective locomotion in environments where robot--terrain interactions cannot be reliably modeled remains a major challenge~\cite{choi2023learning,yim2023proprioception}. Importantly, most existing efforts in modeling and controlling legged locomotion have focused on systems with few legs, where maintaining dynamic stability requires precise coordination of a limited number of contacts and their associated ground reaction forces~\cite{dicarlo2018dynamic,yim2023proprioception,lee2020learning,bellegarda2022cpg}. Consequently, locomotor robustness is often assessed in terms of the ability to maintain stability and avoid falling, with effective self-propulsion implicitly assumed to accompany stable stepping. This assumption, however, does not necessarily hold for multi-legged systems. Additional legs may substantially relax stability constraints, yet the robot can remain stable while failing to make meaningful forward progress~\cite{li2009sensitive}. 
Indeed, we show that although a simulation-trained reinforcement learning policy performed competitively on flat ground, its locomotion performance decreased by more than half on deep granular terrain (where robot--terrain interactions are difficult to simulate accurately) despite maintaining stability. As leg number increases, the primary challenge of locomotion control may therefore shift from maintaining dynamic stability to generating effective self-propulsion across diverse and complex terrains.
It remains unclear whether and how these additional legs can be exploited to enhance locomotor agility, how substantial the resulting performance gains can be, and how these gains depend on the physical characteristics of the environment.

To date, quantitative answers to these questions remain largely elusive, potentially contributing to the limited attention devoted to multi-legged robots. Here, we address these questions to establish a predictive foundation for coordinating redundant legs and determining which legs are functionally necessary for a given task and environment. In doing so, we develop a framework for the task- and environment-specific co-design of morphology and control. This framework enables engineers to move beyond conventional few-legged architectures and systematically determine how many legs a robot should possess, where they should be placed, and how they should be coordinated to maximize locomotion performance under practical constraints on body size and weight. 

\subsection*{Conventional control: less is more}

Adding more legs does not, by itself, improve agility. Realizing the functional benefits of additional legs begins with understanding where to place them and how to control them. Two challenges underlie this control problem. First, redundant appendages substantially increase the dimensionality of the control space. Second, multiple simultaneous contacts create complex robot--terrain interactions (contact-rich dynamics) that are difficult to model because locomotion can be sensitive to contact conditions~\cite{li2009sensitive}. 

A common approach to addressing these challenges is to derive scalable control principles or reduced-order templates from systems with relatively few legs, such as bipeds or quadrupeds, and then extend these templates to systems with many legs~\cite{full1999templates,chong2022general}. Such templates often impose fixed phase coupling among legs. For example, contralateral legs, defined as the left and right legs attached to the same body segment, are commonly coupled with a phase difference of $\pi$, as in bipedal walking and running, quadrupedal trotting and pacing, and alternating-tripod gaits in hexapods~\cite{golubitsky1999symmetry,chong2022general}. The biological systems from which these templates are derived (including myriapods~\cite{manton1952evolution}) exhibit symmetric coordination patterns, attributed in part to the underlying neural architecture: coupled neural oscillators and sensory feedback promote synchronization among limbs~\cite{ijspeert2007swimming,owaki2013simple}. Robotic controllers built on these templates have thus inherited the symmetric coordination patterns of their biological counterparts.

Robotics adopted these constraints for good reason: they enable the control of high-dimensional robotic systems within a low-dimensional control space, substantially simplifying controller design and optimization. Such control principles have led to highly capable robotic systems. For example, the hexapod robot RHex and 16-legged centipede-inspired robots have demonstrated effective locomotion across irregular terrain using simple controllers derived from reduced-order models~\cite{saranli2001rhex,chong2023multilegged}. However, under these coordination constraints, prior work has reported scaling laws in which locomotion speed increases with leg number but exhibits diminishing returns, eventually approaching saturation~\cite{chong2025robust}. For example, a 16-legged robot travels only approximately 50\% farther per gait cycle than a hexapod, despite possessing more than twice as many legs~\cite{chong2025robust}. From this perspective, \textit{\underline{``less is more''}}: a few well-coordinated legs can provide most of the attainable locomotor benefits at a fraction of the hardware cost and control complexity. 

\subsection*{Robophysics: from ``more is different'' to ``more is faster''}

We posit that fully realizing the potential of multi-legged robots requires breaking control templates derived from few-legged systems, a concept akin to ``more is different'' in physics~\cite{anderson}. In interacting physical systems, additional degrees of freedom can give rise to symmetry breaking and emergent behaviors absent from smaller systems. Contralateral symmetry, for example, helps robots with few legs maintain balance and limit unintended turning. When quadrupeds break this symmetry, as in galloping~\cite{hildebrand1977analysis}, they generally rely on dynamic rather than static stability~\cite{alexander2002stability}, making such coordination strategies challenging to implement reliably on complex terrain~\cite{kang2026agile}. In robots with many legs, however, this constraint may become less essential, and alternative coordination patterns may fulfill the same functions while enabling greater locomotor performance.

To understand how increasing leg number reshapes the control space, we first develop a statistical model built from the distribution of displacements produced by randomly sampled contact sequences. The model reveals two competing effects as leg number increases: 1) the number of admissible controllers grows exponentially; and 2) a larger fraction of controllers produces ineffective performance (such as stepping-in-place). Integrating these effects, our model predicts an approximately linear increase in the maximum attainable speed with leg number.

\begin{figure}
	\centering
	\includegraphics[trim=0 0 0 22bp,clip,width=1.0\textwidth]{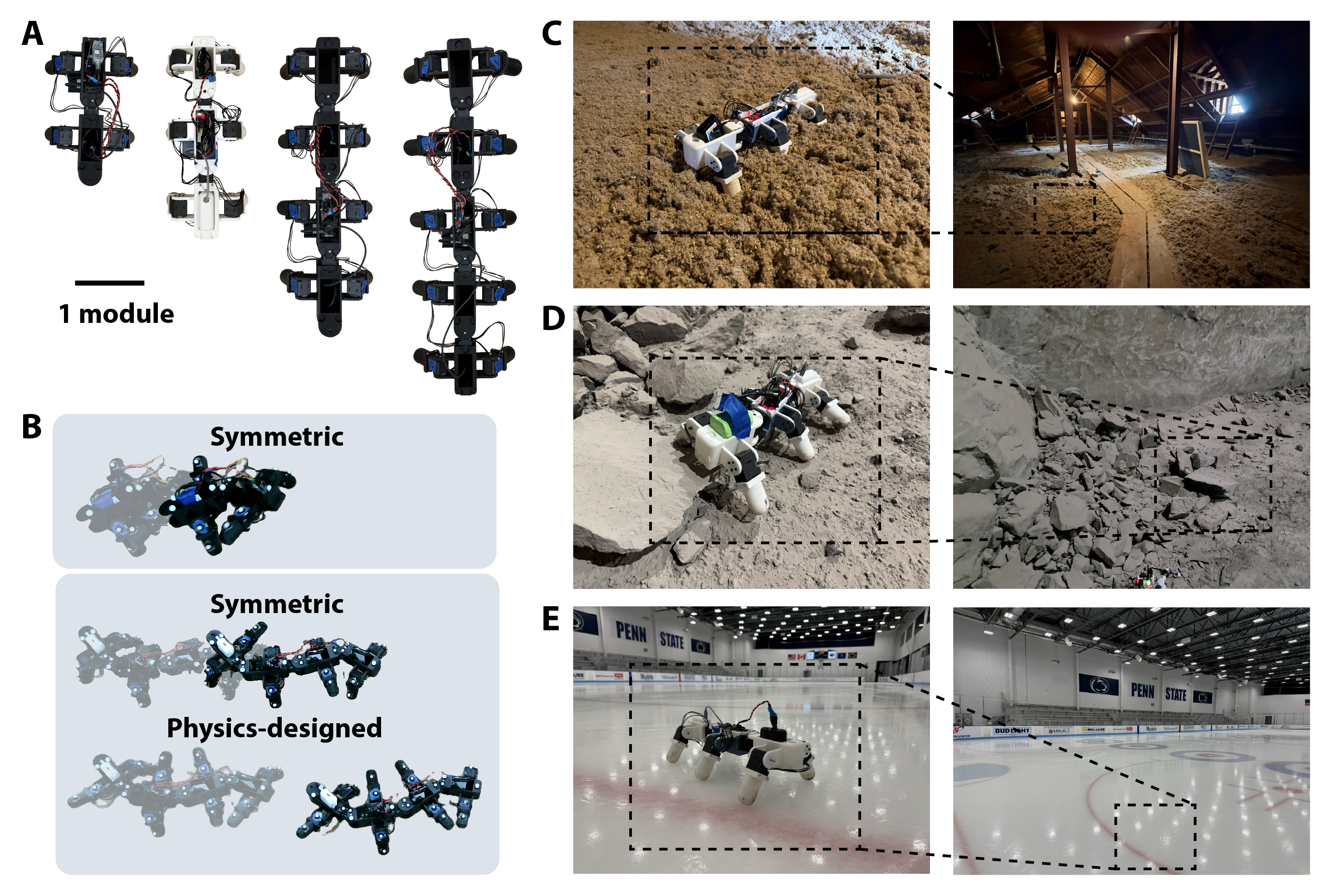}

	\caption{\textbf{Multi-leg control optimization across morphologies and environments.}
		(\textbf{A}) Configurations of 4-, 6-, 8-, and 10-legged robots constructed by incrementally adding identical modules. Scale bar is the length of one module ($\approx 15.5$~cm).
	(\textbf{B}) Top-view composites on flat ground of the 4-legged robot running a conventional symmetric gait and the 8-legged robot running symmetric and physics-designed (optimized) gaits. Faded robot, start of the first gait period; solid robot, position after two periods.
	  The 8-legged robot, using physics-designed asymmetric control, reaches more than double the speed of the quadruped.
    (\textbf{C}) Hexapod robot traversing blown-in insulation in a residential attic.
	(\textbf{D}) The hexapod traversing dusty ground and loose rock in confined passages of an operating limestone mine.
    (\textbf{E}) Hexapod robot traversing an ice rink.}
	\label{fig:1RobotIntro}
\end{figure}

Beyond this statistical prediction, we develop a principled physics-designed framework for identifying the control strategies underlying this scaling relationship. Specifically, we recast multi-legged contact planning as a graph optimization problem. By exploiting the spatiotemporal structure of locomotion, we map this problem onto a class of spin models whose globally optimal solutions can be obtained in polynomial time. On robots with four to ten legs, we find that sustained speed gains require the deliberate introduction and coordination of kinematic asymmetries (e.g., contralateral and ipsilateral asymmetries). Under these control principles, we achieve an approximately linear scaling law of speed with leg number: an 8-legged robot achieves more than twice the locomotion speed of a 4-legged robot (Fig.~\ref{fig:1RobotIntro}B). In contrast, when conventional symmetry constraints are preserved, the marginal benefit of each additional pair of legs diminishes. These findings suggest that diminishing returns in multi-legged locomotion are not an intrinsic physical limitation but instead arise from the symmetry constraints imposed by conventional control templates.

\subsection*{Contact-rich locomotion without predictive terrain models}

Many contemporary approaches to legged locomotion, including model predictive control and reinforcement learning, rely heavily on the availability of predictive models or high-fidelity simulations~\cite{grandia2023perceptive,ha2025learning}. These approaches have demonstrated remarkable success in environments where robot--terrain interactions can be accurately modeled~\cite{hwangbo2019learning, lee2020learning}. For example, in granular media, resistive force theory (RFT) efficiently predicts ground reaction forces and supports simulations for robot learning~\cite{agarwal2023mechanistic,choi2023learning,schiebel2020mitigating}. However, many natural and engineered environments remain difficult to model. In particular, the predictive capability of RFT deteriorates when the characteristic grain size becomes comparable to the robot's dimensions or when locomotion occurs on shallow granular layers where boundary effects dominate~\cite{li2013terradynamics,agarwal2023mechanistic,stone2004local}. 
Similarly, environments such as blown-in insulation in attics, slippery icy surfaces, and loose dust deposits in underground mines exhibit complex and often poorly characterized mechanical properties, making accurate modeling and simulation challenging~\cite{choi2021use,jenelten2019dynamic}. 
In the absence of reliable predictive models, robots often adopt conservative locomotion strategies, sacrificing agility for stability and reliability~\cite{miki2022learning}.

These challenges are particularly consequential for small robots, whose dimensions can approach the characteristic scales of terrain particles, surface features, and material layers~\cite{qian2015dynamics,li2013terradynamics,andrews2026terrain}. At these scales, individual contacts and boundary effects can strongly influence locomotion, increasing the need for control strategies that can be identified directly from physical interactions.

Here, we demonstrate how physics-based control principles can reduce the complexity of gait discovery, enabling effective locomotion strategies to be identified directly on the robot without high-fidelity simulation of each environment. Implemented on a small-scale hexapod (10.5~cm in height and 1.2~kg in mass), this approach identified gaits, within 40~minutes for most substrates, that achieved approximately $0.6$ body lengths per cycle (BL/cyc)\footnote{At the 1-s gait period used for the hexapod terrain tests, 1~BL/cyc is approximately 0.31~m/s.} on granular media of varying depths and on surfaces spanning low to high friction, substantially outperforming the extended-quadruped baseline in every condition tested.  

We next pair this gait library with a proprioceptive terrain classifier to form TAGS (terrain-aware gait switching), which selects the appropriate gait online as the terrain changes. We then evaluate the generalizability of the physics-designed controllers through field experiments in residential attics filled with blown-in insulation, in an operating limestone mine, and on an ice rink (Fig.~\ref{fig:1RobotIntro}C--E), demonstrating agile small-scale locomotion in previously uncharacterized environments.
In these environments, training effective locomotion policies directly through reinforcement learning is particularly challenging because reliable simulations are often unavailable and collecting sufficient training data on hardware is costly. Our physics-designed gaits provide effective initial controllers that can enable robots to explore unfamiliar environments, accumulate interaction data, and subsequently refine their locomotion strategies through learning. Together, these results demonstrate how robots can exploit morphological redundancy to enhance locomotor agility and environmental adaptability beyond conventional gains in stability and robustness.

\section*{Results}

\subsection*{Statistics of contact}\label{Subsect:StatisticsofContacts}
\noindent

We first examined how much locomotor performance can be gained by reorganizing a robot's contact sequence. To do so, we abstract the complex, nonlinear gait design problem into a discrete contact-planning problem. 

For a given robot, an intuitive approach to increasing locomotion speed is to preserve the existing leg--ground contact sequence and increase the amplitudes of leg protraction or body undulation. However, such improvements are ultimately constrained by the robot's geometry (e.g., leg length and joint range of motion); under conventional symmetric stepping patterns, the achievable step length is limited by the effective leg excursion. We therefore take the opposite approach, preserving the kinematic amplitudes and reorganizing which legs contact the ground. Before searching this space for an optimal gait, we first characterize its structure: how many contact sequences exist, and how does the choice of contact sequence relate statistically to locomotion performance?

\begin{figure}
	\centering
	\includegraphics[trim=0 0 0 28bp,clip,width=0.6\textwidth]{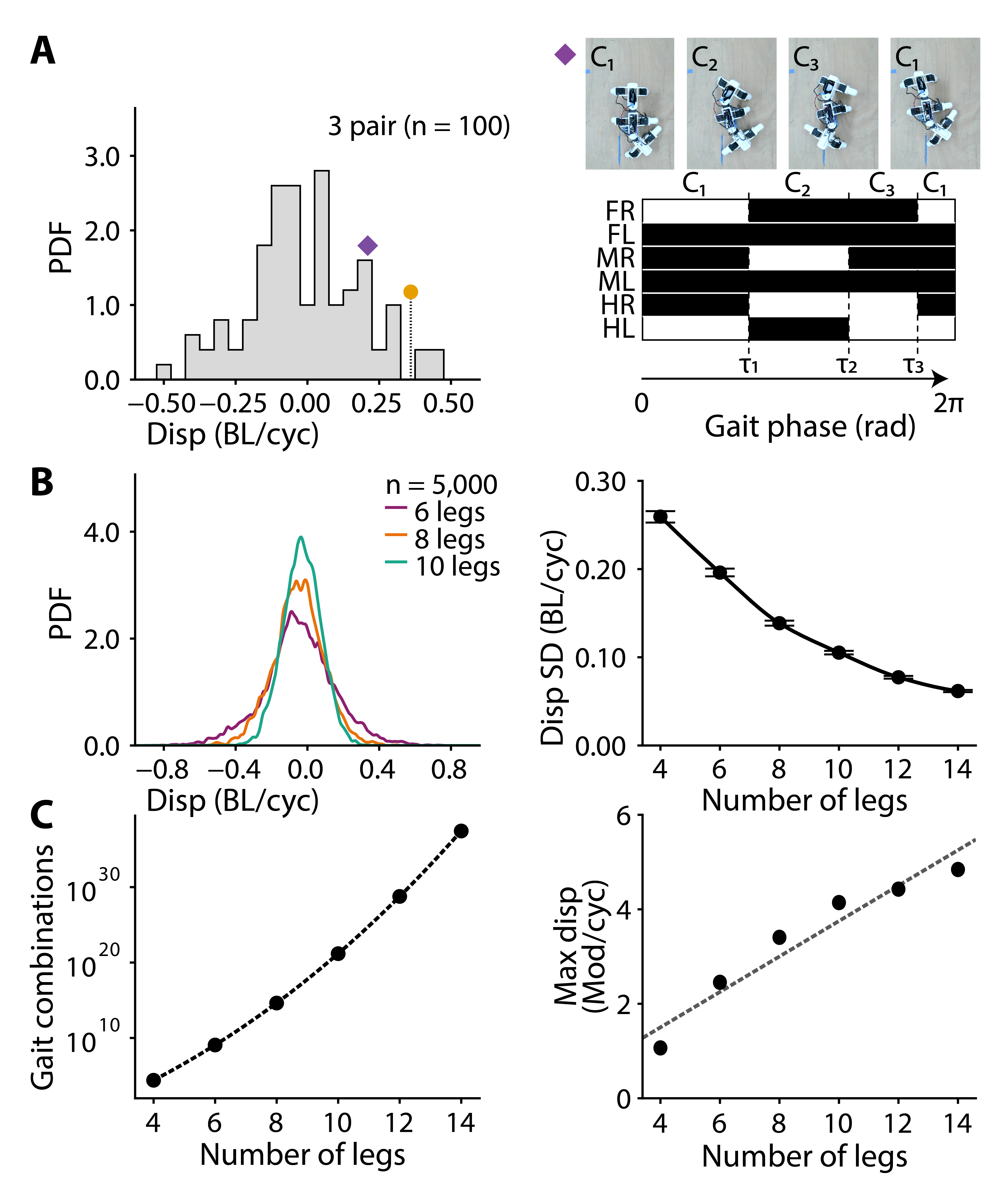} 

	\caption{\textbf{Statistics of contact: theoretically predicted scaling of speed with leg number.}
		(\textbf{A}) \textit{Left}: distribution of signed forward displacement measured on the hexapod for $n=100$ randomly sampled contact sequences.
	Orange circle: conventional symmetric gait.
	The purple diamond marks the sequence shown on the right.
	\textit{Right}: snapshots and gait diagram of that sequence, which cycles through three contact configurations ($C_1\rightarrow C_2\rightarrow C_3$) with switches at phases $\tau_1$, $\tau_2$, and $\tau_3$.
	Black, stance; white, swing. Leg labels: F, M, and H, front, middle, and hind; R and L, right and left.
	(\textbf{B}) \textit{Left}: probability density of displacement for $n=5{,}000$ simulated random contact sequences on robots with 6, 8, and 10 legs.
	\textit{Right}: standard deviation of the displacement distribution versus leg number (4--14 legs). Error bars, 95\% bootstrap confidence interval; line, monotone interpolation through the points.
	(\textbf{C}) \textit{Left}: number of admissible contact sequences (contact configuration order and switch timing) versus leg number (log scale).
	\textit{Right}: predicted maximum displacement in module lengths per cycle.
	Dashed line, linear fit through the origin ($R^2=0.93$, $p=2.7\times10^{-6}$; 4--14 legs).
    One module length (leg-pair spacing, $\approx 15.5$~cm) corresponds to $1/(N-1)$ body lengths for a robot with $N$ leg pairs.}
	\label{fig:2RandomGaitScaling}
\end{figure}

We consider a hexapod robot with two body-bending joints (denoted as $\alpha_1$ and $\alpha_2$), which follow prescribed traveling-wave kinematics (Materials and Methods), and six legs, each with a binary contact state (stance or swing). Of the $2^6 = 64$ possible contact configurations, we restrict our analysis to $24$ stable or marginally stable configurations (Supplementary Methods S4). Each gait is then defined by an ordered sequence of three contact configurations and the three gait phases at which the robot switches between them (Fig.~\ref{fig:2RandomGaitScaling}A). With $24$ configurations and $50$ phase bins per cycle, the hexapod has $24\times23\times22\times\binom{50}{3} = 238{,}022{,}400$ candidate contact sequences, and this number grows rapidly with leg number (Fig.~\ref{fig:2RandomGaitScaling}C). Rather than enumerate individual sequences, we first characterize the statistical properties of this space.

We randomly sampled $n=100$ contact sequences and experimentally measured the corresponding forward displacement per gait cycle on the physical robot (Fig.~\ref{fig:2RandomGaitScaling}A). The measured displacements approximately follow a Gaussian distribution centered near zero (Fig.~\ref{fig:2RandomGaitScaling}A; fig.~\ref{fig:si_qq}), indicating that uniformly sampled contact sequences are approximately equally likely to generate forward or backward locomotion. Nevertheless, the best of these $100$ sequences outperformed the conventional symmetric gait (orange circle in Fig.~\ref{fig:2RandomGaitScaling}A), even though the sample covers less than $10^{-4}\%$ of the search space. This suggests that substantial locomotor potential remains unexplored in the exponentially expanding contact space and motivates two questions: (i) what performance can be gained by exploring the entire contact space, and (ii) how does the maximum attainable displacement scale with leg number?

\subsection*{Theoretical prediction: scaling law of performance}\label{Subsect:theoreticalprediction}

To address these questions, we develop a statistical model based on the observed displacement distribution (Supplementary Text S10). Assuming that displacements follow a zero-mean Gaussian distribution, we estimate the maximum attainable displacement as the threshold above which only one of the admissible contact patterns is statistically expected to lie. We calculate this threshold using the inverse cumulative distribution function of the Gaussian distribution. We use this approach to estimate the locomotor potential of a robot morphology without exhaustively exploring its contact space.

We next predict how the maximum attainable locomotion speed scales with leg number. We extend our model to robots with $2N$ legs, requiring at least three stance legs at all times and $N$ contact switches per cycle. Under this criterion, the hexapod has $42$ admissible configurations rather than the $24$ in its flat-terrain library, giving $1{,}350{,}048{,}000$ contact sequences. To characterize the displacement distribution, we simulate $5{,}000$ randomly sampled contact patterns for each robot morphology, ranging from 4 to 14 legs (Supplementary Methods S5). The standard deviation of the resulting displacement distributions, $\sigma(N)$, decreases monotonically with leg number (Fig.~\ref{fig:2RandomGaitScaling}B), indicating that high-performing contact patterns become increasingly rare under random sampling. Moreover, we show analytically that the number of admissible contact patterns, $K(N)$, grows exponentially with leg number (Fig.~\ref{fig:2RandomGaitScaling}C; Supplementary Text S10).

Thus, adding legs introduces two competing effects: (i) it expands the space of admissible contact patterns, raising the likelihood that a high-performing pattern exists; (ii) a larger fraction of these patterns produce conflicting leg actions that yield negligible net displacement. We combine these effects through an extreme-value estimate. To compare robots of different sizes, we normalize displacement by module length, the distance between consecutive leg pairs (Materials and Methods); in our experiments, 1~Mod/cyc $= 1/(N-1)$~BL/cyc $\approx 0.103$~m/s at a gait period of $1.5$~s. 
The resulting estimate increases monotonically from $4$ to $14$ legs (Fig.~\ref{fig:2RandomGaitScaling}C) and is well approximated by a linear scaling ($R^2=0.93$, $p=2.7\times10^{-6}$). 

The exponential expansion of the contact space thus outweighs the narrowing of the displacement distribution: although high-performing gaits become rarer, their predicted maximum performance increases with leg number. This prediction establishes the potential for higher speeds through increased morphological complexity and motivates systematically identifying the contact sequences that realize it.

\subsection*{Graph model of locomotion}

Having predicted that high-performing gaits exist, we next sought to identify them. For a hexapod, the search space contains $238{,}022{,}400$ candidate contact sequences, and its size grows exponentially with leg number, rendering brute-force search impractical. Efficient search instead requires an understanding of how individual contact configurations contribute to displacement. We therefore divide the problem into three steps: (1) characterizing locomotion under a fixed contact configuration, (2) mapping contact changes to locomotion performance, and (3) determining when to switch between configurations. We address the first two steps here and the third under ``Gait design maps onto a solvable spin model.''

\begin{figure}
	\centering
	\includegraphics[trim=0 0 0 28bp,clip,width=0.7\textwidth]{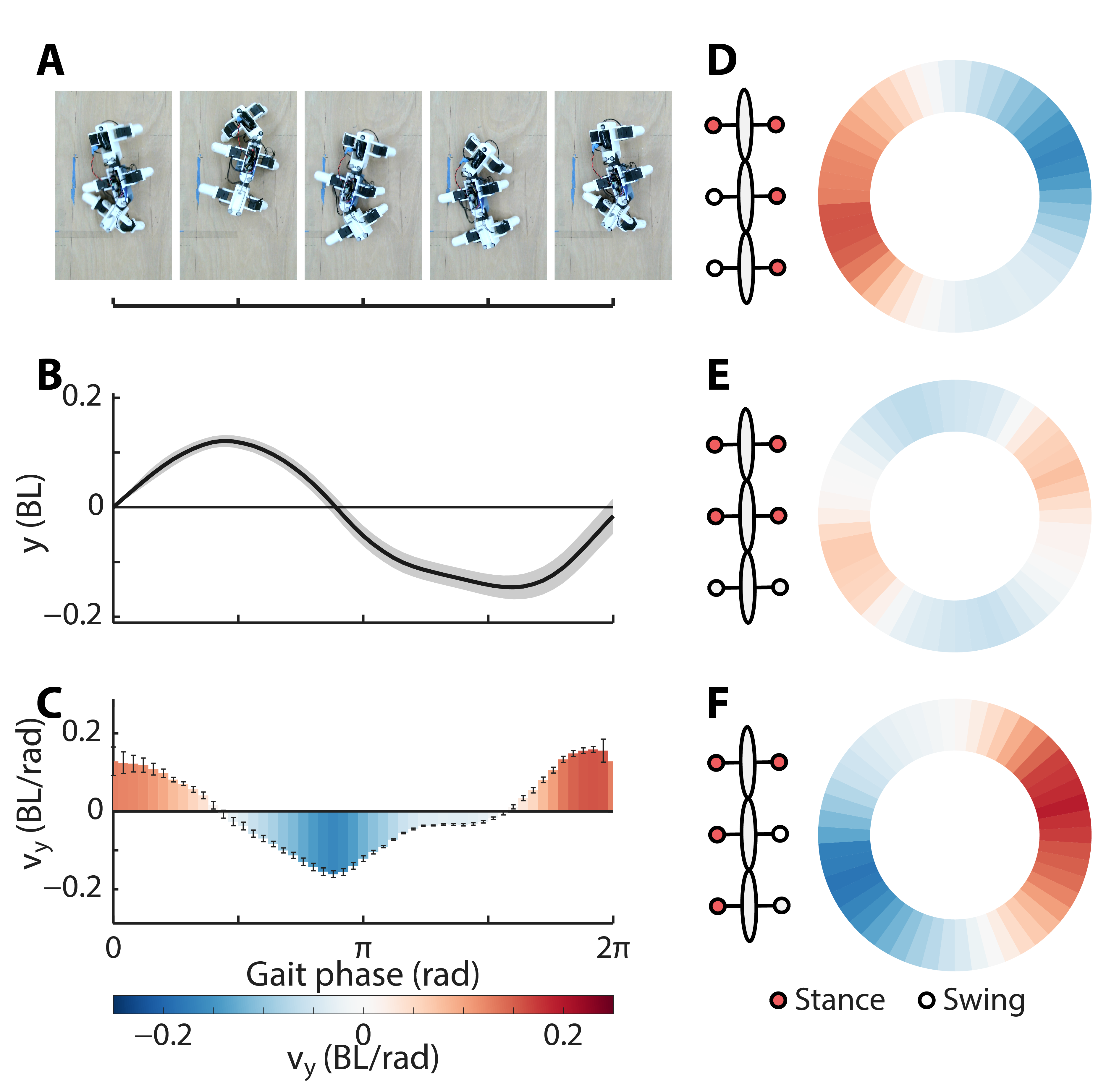} 

	\caption{\textbf{Locomotion with fixed contact configurations.}
	(\textbf{A}) Top-view snapshots over one cycle of prescribed body undulation with middle-left and hind-left legs in swing phase.
	(\textbf{B}) Forward displacement $y$ versus gait phase for the configuration depicted in (A).
	Line, mean; shading, $\pm$SD across $n=5$ cycles. Net displacement over the cycle is $-0.016\pm0.032$~BL.
	(\textbf{C}) Forward velocity $v_y$ in each of 50 phase bins of the configuration in (A), colored by value (color bar). Error bars, SD across 5 cycles.
    (A) to (C) share the phase axis.
	(\textbf{D} to \textbf{F}) Phase-resolved $v_y$ for three contact configurations, plotted on rings with gait phase increasing clockwise.
	Diagrams show each configuration (head at top; filled red circles, legs in stance; open circles, legs in swing).
	(D) represents the contact configuration shown in (A) to (C).
	The phase windows of forward (red) velocity differ among contact configurations.}
	\label{fig:3SingleContactSetup}
\end{figure}

We first measured forward velocity\footnote{The forward body velocity is measured in the center-of-geometry frame (Supplementary Text S11). Our hypothesis H1 is based on the center-of-geometry reference frame.} profiles over a complete cycle of prescribed body kinematics under three distinct, fixed contact configurations (Fig.~\ref{fig:3SingleContactSetup}, D to F). In all three cases, the robot moved substantially forward and backward within the cycle (up to 0.15~BL), yet net displacement remained near zero ($-0.016\pm0.032$~BL for the configuration in Fig.~\ref{fig:3SingleContactSetup}, A to C). Motivated by this, we propose the following hypothesis:

\textit{H1: In most terrestrial environments, for a robot with a fixed contact configuration, the net displacement over a complete gait cycle is low compared with the magnitude of displacement oscillations within the cycle.
}

The physical justification for H1, including a discussion of an idealized isotropic viscous environment~\cite{shapere1989geometry,becker2003self} and its relation to geometric mechanics~\cite{rieser2024geometric,prasad2023geometric}, is in Supplementary Text S11. Our experiments support H1 across all tested robots and environments.

\begin{figure}
	\centering
	\includegraphics[trim=0 0 0 15bp,clip,width=0.6\textwidth]{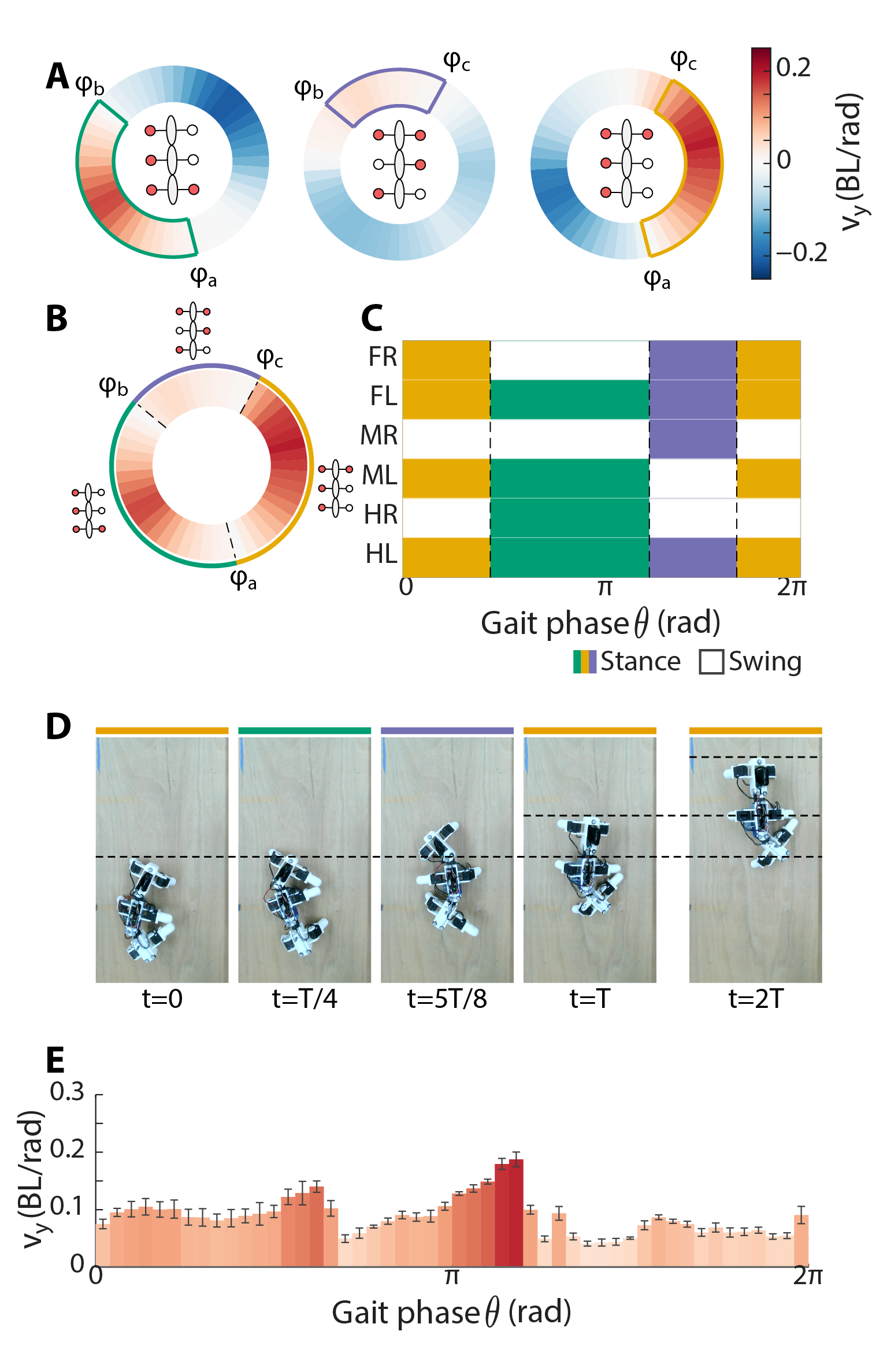}

	\caption{\textbf{Locomotion via contact planning.}
	(\textbf{A}) Phase-resolved $v_y$ rings, as in Fig.~\ref{fig:3SingleContactSetup}D to F, for three contact configurations.
	Outlined arcs mark the phase window in which each configuration is used: green, $\varphi_a$ to $\varphi_b$; purple, $\varphi_b$ to $\varphi_c$; orange, $\varphi_c$ to $\varphi_a$.
	(\textbf{B}) Composite ring assembled from the selected arcs. Dashed lines mark contact switches.
	(\textbf{C}) Resulting contact diagram. Colored, stance (color indicates the active configuration); white, swing.
	(\textbf{D}) Top-view snapshots over two gait periods ($T$). Colored bars show the active configuration; dashed lines track forward progress.
	The gait reaches 0.58~BL/cyc on flat terrain.
	(\textbf{E}) Measured $v_y$ of the composite gait tested on the physical robot in 50 phase bins. Error bars, SD across $5$ cycles.
	Velocity stays positive throughout the cycle. Gait phase in (C) and (E) is shifted by $\pi$ relative to Figs.~\ref{fig:3SingleContactSetup} and~\ref{fig:7HexapodDiffTerrain}E and fig.~\ref{fig:si_edges}.}
	\label{fig:4OptimizedGait}
\end{figure}

With a physical understanding of fixed-contact dynamics, we next model the contact change. We notice that the phases at which each configuration produced positive forward velocity differed (Fig.~\ref{fig:3SingleContactSetup}, D to F). This observation suggests a simple strategy: by switching between contact configurations at appropriate phases, the robot can combine the forward-producing portions of each velocity profile and avoid their backward-producing counterparts (Fig.~\ref{fig:4OptimizedGait}, A to C). We validate our approach with robot experiments. A gait constructed in this manner maintained positive forward velocity throughout the cycle (Fig.~\ref{fig:4OptimizedGait}E) and achieved $0.58$~BL/cyc on flat terrain (Fig.~\ref{fig:4OptimizedGait}D), compared with $0.50$~BL/cyc for the extended-quadruped baseline.

Building on this insight, we formulate contact planning~\cite{chong2023optimizing} with all contact configurations as a graph optimization problem (Fig.~\ref{fig:5GraphOptimization}, A to C; details in Supplementary Text S12). Each node represents a combination of a contact configuration ($i$) and a phase of the body shape kinematics ($j$). Each edge represents either a change in body shape, weighted by the resulting displacement, or a switch in contact configuration at a fixed shape, penalized to account for its time and energetic cost. A gait corresponds to a closed path through this graph that advances once through the gait cycle, and gait discovery reduces to identifying the closed path that maximizes net forward displacement. Because each fixed configuration is approximately conservative (H1), we treat edge weights as additive. 

\begin{figure}
	\centering
	\includegraphics[trim=0 0 0 10bp,clip,width=0.7\textwidth]{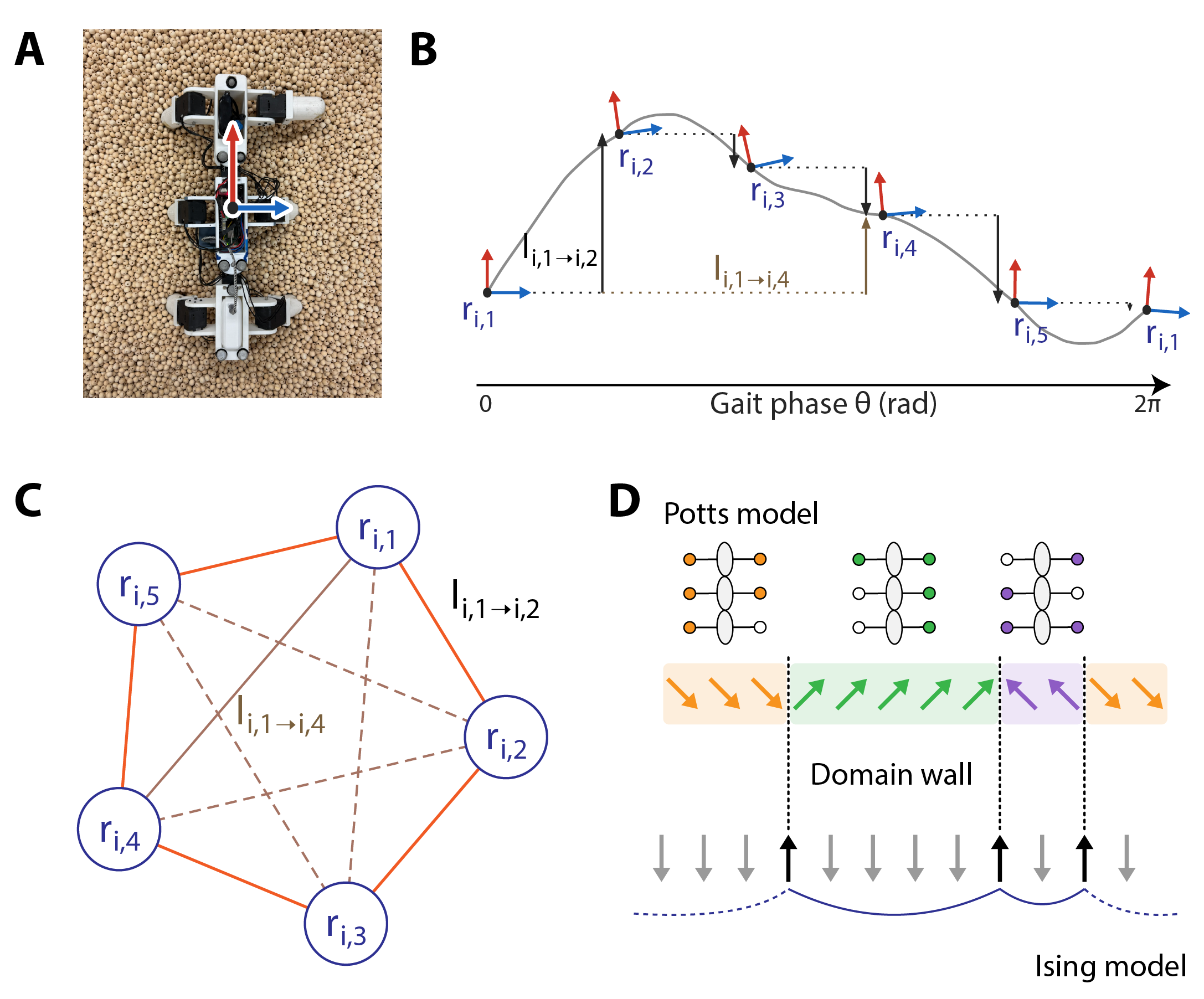}

	\caption{\textbf{Gait design using spin models.}
    (\textbf{A}) Top-down view of the hexapod robot showing the average-body coordinate frame.
    (\textbf{B}) Measured forward displacement $l_i(\theta)$ of the average-body frame under the fixed contact configuration shown in (A), plotted against gait phase $\theta$. Each sampled state $r_{i,j}$ corresponds to a node in the graph, where $i$ indexes the contact configuration and $j$ indexes the gait phase. The edge $l_{i,1\rightarrow i,2}$ connecting nodes $r_{i,1}$ and $r_{i,2}$ represents the displacement generated during the corresponding phase progression. Edges can also connect non-neighboring states, e.g., $l_{i,1\rightarrow i,4}$.
    (\textbf{C}) Graph representation constructed from the experimentally measured displacement profile in (B). Solid red edges connect neighboring phase samples; the solid brown edge is the example $l_{i,1\rightarrow i,4}$; dashed brown edges connect non-neighboring phase samples. The weight of each non-neighboring edge can be obtained by summing the weights of the constituent neighboring edges, e.g., $l_{i,1\rightarrow i,4} = l_{i,1\rightarrow i,2}+l_{i,2\rightarrow i,3}+l_{i,3\rightarrow i,4}$.
	(\textbf{D})  Ground-state duality between the Potts model and the Ising model.
    Each contact configuration $I(i)$ is a Potts spin state (icons as in Fig.~\ref{fig:3SingleContactSetup}D).
    In the Potts model, each lattice site is a gait phase, and its spin is the contact configuration used there.
    Dotted lines mark domain walls, where the configuration changes.
    In the dual Ising model, spins point up at domain walls and down elsewhere; arcs denote the effective long-range coupling between consecutive walls.}

	\label{fig:5GraphOptimization}
\end{figure}

Notably, we obtain the weights directly from experiment: instead of a predictive model of robot--terrain interactions, the approach requires only each configuration's measured velocity profile, which takes approximately 30~minutes to an hour to collect for the hexapod on a new substrate.

\subsection*{Gait design maps onto a solvable spin model}\label{Subsec:IsingModel}

Directly searching for an optimal gait remains computationally expensive because the number of possible contact sequences grows exponentially with the number of legs. We therefore exploit a connection between multi-legged locomotion and spin models in statistical mechanics.

Specifically, we map the contact-planning problem onto a Potts model~\cite{wu1982potts} (Supplementary Text S12), in which each lattice site represents a body shape kinematic phase, each spin state represents a contact configuration, and the local magnetic field represents the displacement generated by the corresponding contact configuration. The physical cost of switching contacts is represented by ferromagnetic interactions between neighboring spins, favoring the persistence of contact configurations across consecutive gait phases. Under this mapping, identifying the optimal gait becomes equivalent to finding the ground state of a spin system (Fig.~\ref{fig:5GraphOptimization}).

The key insight enabling efficient optimization arises from the approximately conservative nature of locomotion under fixed contact configurations. Because displacement within a configuration is conservative, once the timing of contact switches is determined, the optimal configuration between consecutive switches can be identified independently in the reduced formulation. This property establishes a ground-state duality between the multi-state Potts model and a binary, long-range Ising model in which each binary variable indicates whether a contact switch occurs at a particular gait phase (Fig.~\ref{fig:5GraphOptimization}D). Rather than simultaneously searching for which contact configurations to use and when to switch between them, the search reduces to determining when to switch. For a fixed number of switches, this transformation reduces the combinatorial optimization to a polynomial-time problem, $O(M^K)$, where $M$ is the number of phase bins and $K$ is the number of contact switches. The derivation is in Supplementary Text S12. 
For the hexapod, with 50 phase bins and 24 admissible contact configurations, the solver evaluated 19,600 boundary sets, whereas direct enumeration would require 238,698,624 distinct periodic contact sequences with at most three switches.
For the 10-legged robot with the same phase resolution, 708 admissible contact configurations, and four candidate switch boundaries, the corresponding counts are 230,300 boundary sets and approximately $5.75\times10^{16}$ distinct periodic contact sequences with at most four switches. 
The boundary search therefore reduces the number of candidates by a factor of $2.50\times10^{11}$ in the 10-legged case. 

A key property of our framework is that, under our graph model of locomotion, it is guaranteed to find the globally optimal gait of the discrete problem, even though the graph for robots with many legs can contain tens of thousands of nodes and the number of possible contact sequences grows exponentially with leg number. Because the mapping from the Potts model to the dual Ising model preserves the ground state, the search reduces to choosing when to switch contacts, and the global optimum for a given number of switches can be exactly obtained in polynomial time. The resulting gait attains the largest predicted forward displacement among all contact sequences within the contact library and switch limit, providing a quantitative benchmark for the locomotor performance achievable within the prescribed kinematics.

Beyond computational efficiency, this statistical-mechanics formulation provides two physical insights.

First, the framework can incorporate environmental heterogeneity and uncertainty (Supplementary Text S13). In challenging environments, contact configurations no longer produce perfectly reproducible responses; this variation can be interpreted as disorder in the local magnetic fields and, consequently, in the interactions of the dual Ising model. By preserving the conservative structure under these perturbations, the same framework can identify effective gaits and evaluate their sensitivity to uncertainty, without requiring a detailed predictive model of robot--terrain interactions.

Second, the framework quantifies the functional contribution of individual legs. By selectively restricting the available contact configurations and re-optimizing the gait, we can determine how fixing legs in continuous contact or non-contact affects the predicted maximum performance (Supplementary Text S14). If the optimal performance remains unchanged, we may replace the corresponding legs with passive appendages or potentially remove them, respectively, subject to experimental validation. This extends our framework beyond gait optimization to the systematic co-design of morphology and control for specific tasks and environments. 

\subsection*{Application to general multi-legged systems}\label{Subsec: Multi-legged systems}

Our statistical model predicts that the maximum attainable speed increases approximately linearly with leg number. To test whether optimized gaits on physical robots follow this trend, we applied our framework to robots with 4, 6, 8, and 10 legs constructed from identical modules. Each module contains one yaw body joint, which rotates in the lateral plane and connects two consecutive leg pairs. For each morphology, we measured the graph edge weights on the same flat surface, identified high-performance contact sequences with the spin-model solver, and evaluated the resulting gaits on the corresponding robot with a gait period of 1.5~s. Displacement is reported in module lengths per cycle (Mod/cyc), where one module length is the fixed spacing between consecutive leg pairs. In our experiments, 1~Mod/cyc $\approx 0.103$~m/s at the fixed gait period of $1.5$~s.

\begin{figure}
	\centering
	\includegraphics[trim=0 0 0 21bp,clip,width=0.85\textwidth]{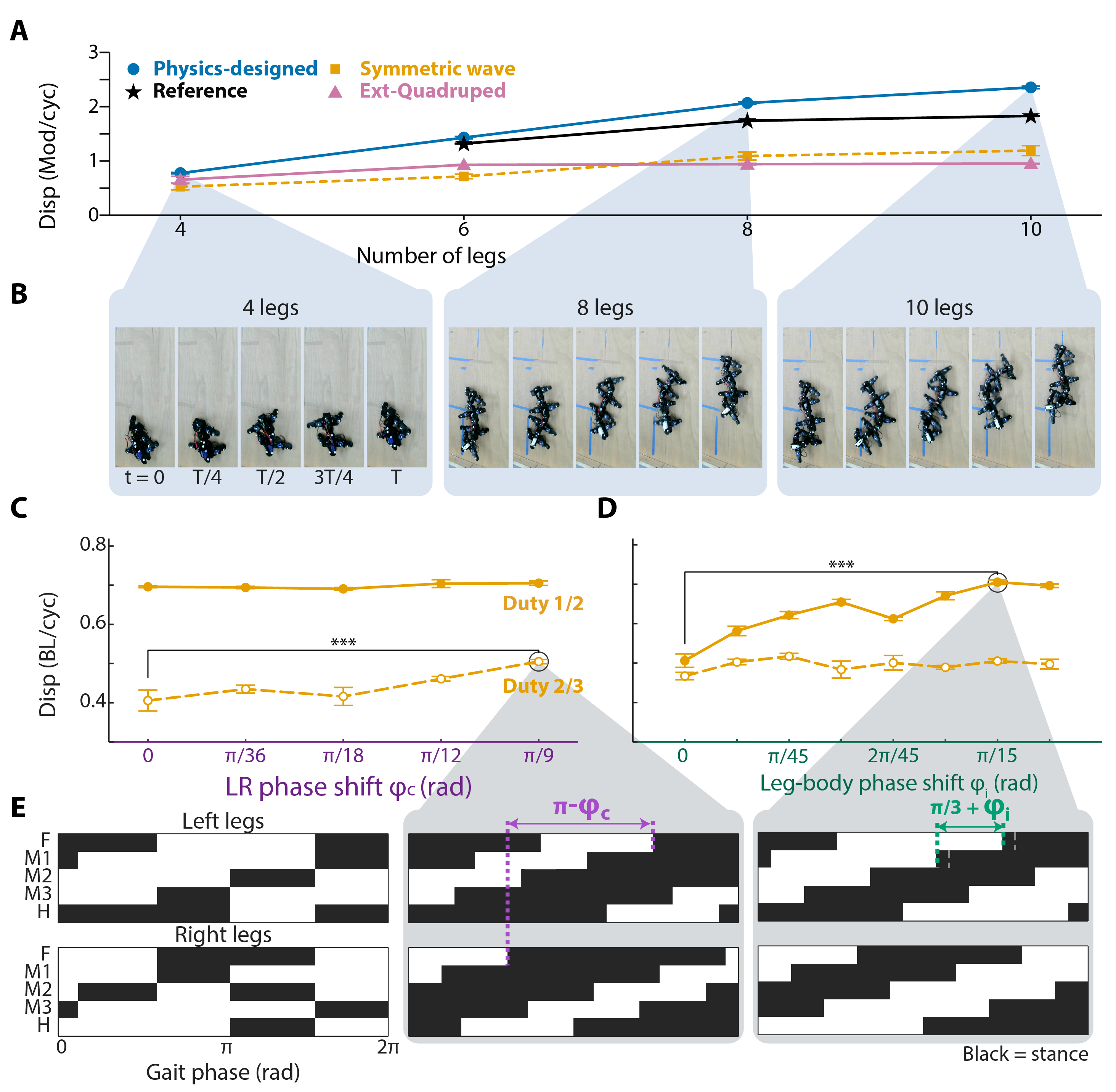}

	\caption{\textbf{Asymmetry-induced high-performing multi-legged locomotion.}
		(\textbf{A}) Experimental scaling of displacement per cycle with leg number for robots with 4 to 10 legs.
	Displacement is normalized by module length (defined in Fig.~\ref{fig:2RandomGaitScaling}) so that robots of different sizes can be compared.
	Blue circles, physics-designed gaits; orange squares, symmetric traveling-wave gait;
	pink triangles, extended-quadruped gait; black stars, predictions from reference~\cite{chong2025robust} under symmetric coordination.
	With more legs, the physics-designed gaits provide a near-linear increase in speed, consistent with the statistical prediction in Fig.~\ref{fig:2RandomGaitScaling}C.
	The symmetric baselines gain less from added legs and level off.
	Error bars, SD across $4$ trials.
	(\textbf{B}) Top-view snapshots over one period ($T$) of the physics-designed gaits on the 4-, 8-, and 10-legged robots, showing the longer stride per cycle as legs are added.
	(\textbf{C} and \textbf{D}) Symmetry breaking appears to underlie this scaling. Plots share y-axis labels.
	(C) Displacement versus contralateral asymmetry at duty factors $D=1/2$ (filled) and $D=2/3$ (open); 0~rad is the symmetric reference.
	(D) Displacement versus ipsilateral asymmetry.
	Contralateral asymmetry improves performance at $D=2/3$, and ipsilateral asymmetry at $D=1/2$.
	$^{***}p<0.001$ (Student's t-test).
	(\textbf{E}) Gait diagrams of the 10-legged robot for left and right legs (F, front; M1 to M3, middle; H, hind). Black, stance; white, swing.
	Left pair, physics-designed gait; middle and right pairs, gaits at the circled conditions in (C) and (D).}
	\label{fig:6GaitScaling}
\end{figure}

With physics-designed gaits, displacement per cycle increased from 0.78~Mod/cyc for the 4-legged robot to 2.07~Mod/cyc for the 8-legged robot (more than double) and 2.36~Mod/cyc for the 10-legged robot (Fig.~\ref{fig:6GaitScaling}A). 

As a baseline, we evaluated the scaling of robot speed under conventional control strategies that couple leg contacts to body undulation through two phase relationships: (i) contralateral anti-phase coupling, $c_i^l(\phi)=c_i^r(\phi+\pi)$, and (ii) ipsilateral phase coupling that matches the spatial wave number of the leg-contact pattern to that of the body undulation, $c_{i+1}^r(\phi)=c_i^r(\phi+\phi_b)$, where $\phi_b$ is the phase offset between adjacent body joints ($\pi/3$ for the 10-legged robot), and $c_i^l$ and $c_i^r$ denote the contact states of the left and right legs on segment $i$, respectively. For a 4-legged robot, which has a single body joint, we set $\phi_b=\pi$, and this coordination reduces to a trotting gait~\cite{hildebrand1965symmetrical,chong2022general}. These gaits gained much less speed from added legs, reaching only \(1.19\)~Mod/cyc at ten legs, approximately half the displacement achieved by the physics-designed gait (\(2.36\)~Mod/cyc). This growing performance gap with increasing leg number motivated us to investigate how relaxing each of these symmetry constraints contributes to enhanced locomotion (see ``Dynamically balanced asymmetry for high-performing multi-legged locomotion'').

A second baseline, the extended-quadruped gait, extends quadrupedal coordination to additional legs using a fixed phase increment of $\pi k$ between segments for both body undulation and leg contact, $\alpha_i(t)=A\sin(\omega t+\pi k i)$ and $c_{i+1}^r(\phi)=c_i^r(\phi+\pi k)$. Details are in Materials and Methods and Supplementary Methods S3 (fig.~\ref{fig:si_baselines}). This baseline also exhibited diminishing gains with each additional pair of legs, reaching only 0.95~Mod/cyc at ten legs. 

As a third reference, we include the speeds predicted by a recent model of multi-legged scaling under symmetric coordination~\cite{chong2025robust}. These predictions correspond to that study's robot, whose legs also protract and retract to generate additional thrust, and therefore serve as a reference for the trend rather than as a direct comparison. Despite this additional degree of freedom, the predicted speeds fell increasingly below our measured speeds at eight and ten legs (Fig.~\ref{fig:6GaitScaling}A).

\subsection*{Dynamically balanced asymmetry for high-performing multi-legged locomotion}\label{Subsec: Multi-legged systems analysis}

Having established that the physics-designed gaits outperform symmetric gaits, we next identified which coordination features account for this performance. The physics-designed contact patterns of the 10-legged robot (Fig.~\ref{fig:6GaitScaling}E) can be approximated by traveling waves, which we fit to quantify deviations from conventional phase coupling: $c_i^r(\phi) = c_i^l(\phi+\pi-\phi_c)$ and $c_{i+1}^r(\phi) = c_i^r(\phi+\pi/3+\phi_i)$, where $\phi_c$ denotes the deviation from contralateral anti-phase coupling; $\phi_i$ denotes the deviation per leg pair from ipsilateral phase coupling, where $\pi/3$ is the phase offset between adjacent body joints of the 10-legged robot. Fitting details are in Supplementary Methods S3. The fitted parameters, $\phi_c=\pi/9$ and $\phi_i=\pi/15$, are both nonzero, indicating that the physics-designed gaits break contralateral and ipsilateral symmetry simultaneously.

To test whether these asymmetries underlie the performance gain, we varied each asymmetry independently on the 10-legged robot. Each sweep was conducted at two duty factors, $D=1/2$ and $D=2/3$, where $D$ denotes the fraction of the gait cycle during which a leg is prescribed in stance, to determine whether the benefit of each asymmetry depends on the number of legs simultaneously supporting the body. 

With the ipsilateral phase shift $\phi_i$ held at $\pi/15$ per segment, we varied $\phi_c$ from $0$ (anti-phase) to $\pi/9$ (Fig.~\ref{fig:6GaitScaling}C). At $D=2/3$, contralateral asymmetry increased displacement from 0.41 to 0.50~BL/cyc, whereas at $D=1/2$ it had no measurable effect. With $\phi_c$ held at $\pi/9$, we then varied $\phi_i$ from $0$ to $7\pi/90$ per segment (Fig.~\ref{fig:6GaitScaling}D). At $D=1/2$, displacement increased by $39\%$, from 0.51 to 0.71~BL/cyc, with a maximum at $\pi/15$ per segment, whereas at $D=2/3$ it changed little. These results indicate that, at $D=1/2$, locomotion performance improves when the leg-contact wave, a wave that travels from tail to head, has a larger phase offset between adjacent segments than the body wave.

These experiments show that the benefit of breaking a given symmetry depends on duty factor: ipsilateral asymmetry improves performance at a lower duty factor ($D=1/2$), whereas contralateral asymmetry improves performance at a higher duty factor ($D=2/3$). Contralateral asymmetry shifts left and right footfalls away from even temporal spacing, a characteristic feature of asymmetrical gaits such as galloping~\cite{hildebrand1977analysis}. We hypothesize that both contralateral and ipsilateral asymmetries enhance locomotion performance by modulating the trade-off between stability and speed. An analogous trade-off occurs in quadrupedal locomotion, where the transition from symmetric trotting to asymmetric galloping enables higher speeds but places greater demands on dynamic stability. Similarly, in a 10-legged robot, stability and propulsion depend jointly on duty factor, contralateral asymmetry, and ipsilateral asymmetry. Achieving high-performance locomotion therefore requires appropriately coordinating these asymmetries according to the duty factor and locomotor conditions.

Together, these results suggest that realizing the functional benefits of additional legs requires relaxing the contralateral symmetry and ipsilateral phase coupling commonly imposed on few-legged systems. By appropriately balancing the resulting asymmetries, multi-legged robots can access a distinct scaling regime in which locomotion speed continues to increase approximately linearly with leg number over the investigated range.

\subsection*{Application to a hexapod across diverse terrains}

We next examined the second potential benefit of additional legs: adaptability to diverse environments. Many environments in which multi-legged robots could be most useful are also among the most difficult to simulate. 

To illustrate the challenges of simulation-based learning in such environments, we implemented a conventional reinforcement learning (RL) approach as a baseline. We trained the policy with massively parallel RL~\cite{rudin2022learning} in Isaac Lab~\cite{mittal2025isaaclab} on flat ground using a binary action space consistent with the contact representation in our framework. During training, we employed domain randomization~\cite{tobin2017domain,peng2018sim} to improve the robustness and generalizability of the learned policy (see Supplementary Methods S8 for details). On flat terrain, where robot--terrain interactions can be reasonably approximated in simulation, the RL baseline achieved locomotion performance comparable to that of the physics-designed gait (approximately 12\% higher). This is likely because the non-periodic policy can correct heading across multiple cycles and because it averaged approximately 4.6 contact changes per cycle, exceeding the four-switch limit of the physics-designed gait (Supplementary Methods S8 and Supplementary Text S12). However, when deployed on deep granular media, whose complex robot--terrain interactions were not captured during training, the performance of the learned policy decreased substantially, reaching only approximately 50\% of its performance on flat terrain. Notably, this deterioration occurred despite the robot maintaining stability, highlighting that effective self-propulsion, rather than stability alone, can constitute a major challenge for multi-legged locomotion in previously unmodeled environments.

To bypass simulation, we measured edge weights to identify effective gaits across substrates (Supplementary Methods S6). We selected granular media as a challenging environment, with depths from 0~mm to 40~mm, and also tested three friction coefficients on noiseless flat terrain, $\mu = 0.18$, $0.50$, and $0.72$ (Supplementary Methods S2). For most environments, we identified effective gaits within 40~minutes, including 30~minutes to measure the graph edge weights. Measuring took about an hour for the 20 and 40~mm beads because of the time needed to reset the robot position after a cycle. Additionally, we interpolated the gait for 30~mm between the 20 and 40~mm gaits by changing the duty factor (Supplementary Methods S6). Because no simulator is required, this approach is particularly suited to substrates such as granular media. 

\subsubsection*{Granular media with varying depth}

\begin{figure}
	\centering
	\includegraphics[trim=0 0 0 36bp,clip,width=0.9\textwidth]{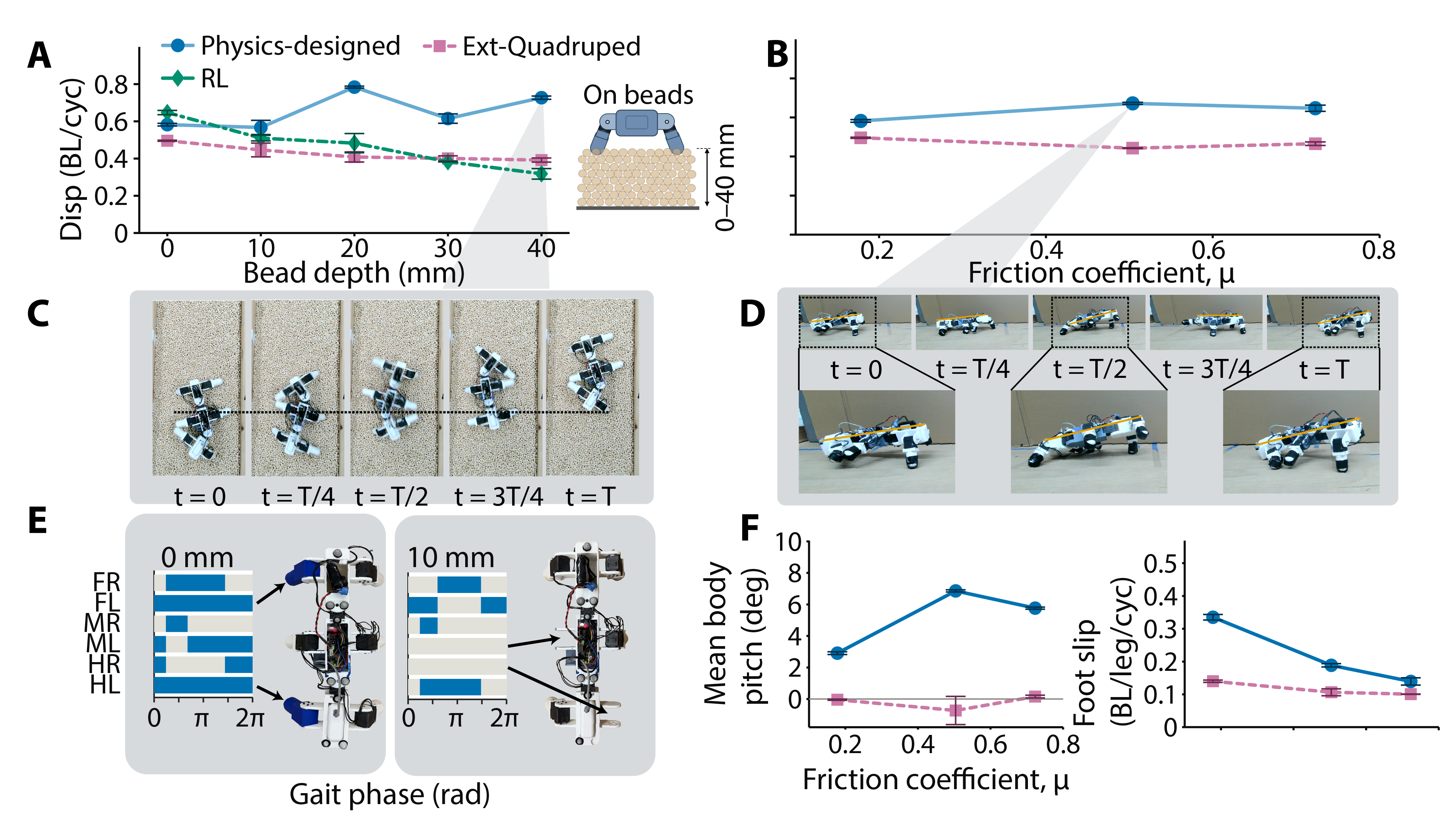}

	\caption{\textbf{Adaptive hexapod locomotion via physics-designed gaits.}
		(\textbf{A}) \textit{Left}: displacement versus depth of granular media (bead diameter $10$~mm) for physics-designed gaits (blue), the extended-quadruped gait (pink), and a reinforcement learning policy (green). \textit{Right}: schematic of the granular bed (0 to 40~mm deep).
	Error bars, SD across $4$ trials, except $5$ for the extended-quadruped gait at 0 to 30~mm and $3$ for the reinforcement learning policy at 10 and 30~mm, where one outlier was excluded (Supplementary Methods S1).
	(\textbf{B}) Displacement versus friction coefficient $\mu$ (wood $0.18$, rubber pads $0.50$, anti-slip mat $0.72$) across flat terrain for physics-designed gaits and the extended-quadruped gait. Shares y-axis labels with (A). Error bars, SD across $4$ trials, except $5$ for the extended-quadruped gait on wood.
	(\textbf{C}) Top-view snapshots of the physics-designed gait on 40~mm of beads over one period. Dotted line, start position.
	(\textbf{D}) Side-view snapshots of the physics-designed gait with rubber pads, $\mu=0.50$. Orange line, body pitch.
	(\textbf{E}) Optimized gait diagrams (blue, stance; gray, swing) at 0 and 10~mm depth.
	At 0~mm, front-left and hind-left legs stay in stance throughout and can be replaced by passive supports (blue legs).
	At 10~mm, middle-left and hind-right legs stay in swing throughout and can be removed.
	(\textbf{F}) \textit{Left}: mean body pitch versus friction coefficient. \textit{Right}: foot slip per leg per cycle versus friction coefficient. Plots share x-axis labels. Error bars, SD across $4$ trials, except $5$ on wood for the pitch of the extended-quadruped gait and the slip of the physics-designed gait.}
	\label{fig:7HexapodDiffTerrain}
\end{figure}

We first evaluated locomotion on shallow granular media, where boundary effects~\cite{stone2004local,li2013terradynamics} and transient substrate dynamics~\cite{agarwal2021surprising} complicate modeling and control. 
The physics-designed gaits achieved at least 0.57~BL/cyc at every tested depth (Fig.~\ref{fig:7HexapodDiffTerrain}A), whereas the performance of the extended-quadruped and RL baselines decreased with depth, from 0.50 and 0.65~BL/cyc on the bare surface to 0.39 and 0.31~BL/cyc at 40~mm. Relative to the extended-quadruped gait, the advantage of the physics-designed gaits increased from 16\% on the bare surface to as much as 95\% at 20~mm. 

The optimized contact patterns also revealed environment-dependent roles for individual legs (Fig.~\ref{fig:7HexapodDiffTerrain}E). On flat wood, the front-left and hind-left legs remained in stance throughout the cycle, serving only as supports, which suggests that replacing them with non-actuated components would leave forward displacement unchanged.
On shallow granular media (10~mm), the middle-left and hind-right legs remained in swing throughout the cycle, indicating that they could be removed without reducing performance. Hardware experiments with non-actuated and removed legs qualitatively support these predictions (movie S1). These results distinguish the contributions of active propulsion and passive support, suggesting that the functional value of an appendage can depend on the substrate.

\subsubsection*{Flat terrain with different friction}

We next evaluated locomotion on flat surfaces with friction coefficients from $0.18$ to $0.72$ (Fig.~\ref{fig:7HexapodDiffTerrain}B). The physics-designed gaits maintained approximately $0.6$~BL/cyc across all tested conditions, whereas the extended-quadruped gait ranged from 0.45 to 0.50~BL/cyc. 

To understand this difference, we examined how each gait accommodates the competing kinematic constraints imposed by multiple simultaneous ground contacts (Fig.~\ref{fig:7HexapodDiffTerrain}B, D, and F). Strictly enforcing these constraints, such that all stance legs remain stationary relative to the ground, substantially restricts the space of admissible coordination patterns. The extended-quadruped gait, which employs an alternating-tripod contact pattern~\cite{saranli2001rhex}, exemplifies a strategy that largely satisfies these no-slip constraints. Consistent with this, experiments show that the extended-quadruped gait exhibits minimal foot slippage on both low- and high-friction surfaces, but achieves only modest locomotion performance across the tested conditions (Fig.~\ref{fig:7HexapodDiffTerrain}B and F). These observations suggest that minimizing foot slippage, although a common objective in conventional gait design~\cite{chong2023self}, may restrict the locomotor capabilities of multi-legged robots.

Beyond the no-slip assumption, previous studies have identified frictional slip as an effective mechanism for accommodating incompatible contact constraints~\cite{zhao2020multi,chong2023self}. On low-friction surfaces, foot slippage readily accommodates these kinematic incompatibilities, allowing the robot to access coordination patterns that would otherwise be prohibited by strict no-slip constraints. Indeed, as shown in Fig.~\ref{fig:7HexapodDiffTerrain}F (\textit{right}), the physics-designed gait exhibits substantial foot slippage on low-friction surfaces while outperforming the extended-quadruped gait. 

On high-friction surfaces, accommodating incompatible contact constraints through slip requires greater forces, potentially increasing internal mechanical loads and degrading locomotion performance. Instead, the physics-designed gait keeps the body pitched upward for most of the cycle, rather than rocking about level as it does on flat wood (Fig.~\ref{fig:7HexapodDiffTerrain}D and F (\textit{left}); Supplementary Methods S7). With the body pitched upward, the center of mass shifts to the rear, and the forelegs, originally prescribed to be in stance, lose contact with the ground. This effectively reduces the hexapod to a quadruped supported by its hind and middle legs, relieving incompatible kinematic constraints.

Together, these observations reveal two mechanisms by which the physics-designed gaits, one optimized for each surface with the same prescribed body kinematics, accommodate incompatible contact constraints: frictional slip on low-friction surfaces and dynamic contact release through sustained upward pitch on high-friction surfaces. This versatility allows the robot to maintain high locomotion performance across a broad range of frictional conditions.

\subsection*{Physics-guided learning for online gait selection}

Each physics-designed gait is tailored to a characterized substrate; yet, in practice, terrain conditions can change without warning. Vision alone struggles to detect these changes, particularly in mechanically relevant properties such as granular depth and surface friction~\cite{miki2022learning}. Additionally, learning a locomotion policy end-to-end typically requires either a reliable simulator, which is often unavailable for these environments, or extensive training on physical hardware~\cite{ha2025learning, smith2022walk}.

\begin{figure}
	\centering
	\includegraphics[trim=0 0 0 18bp,clip,width=0.75\textwidth]{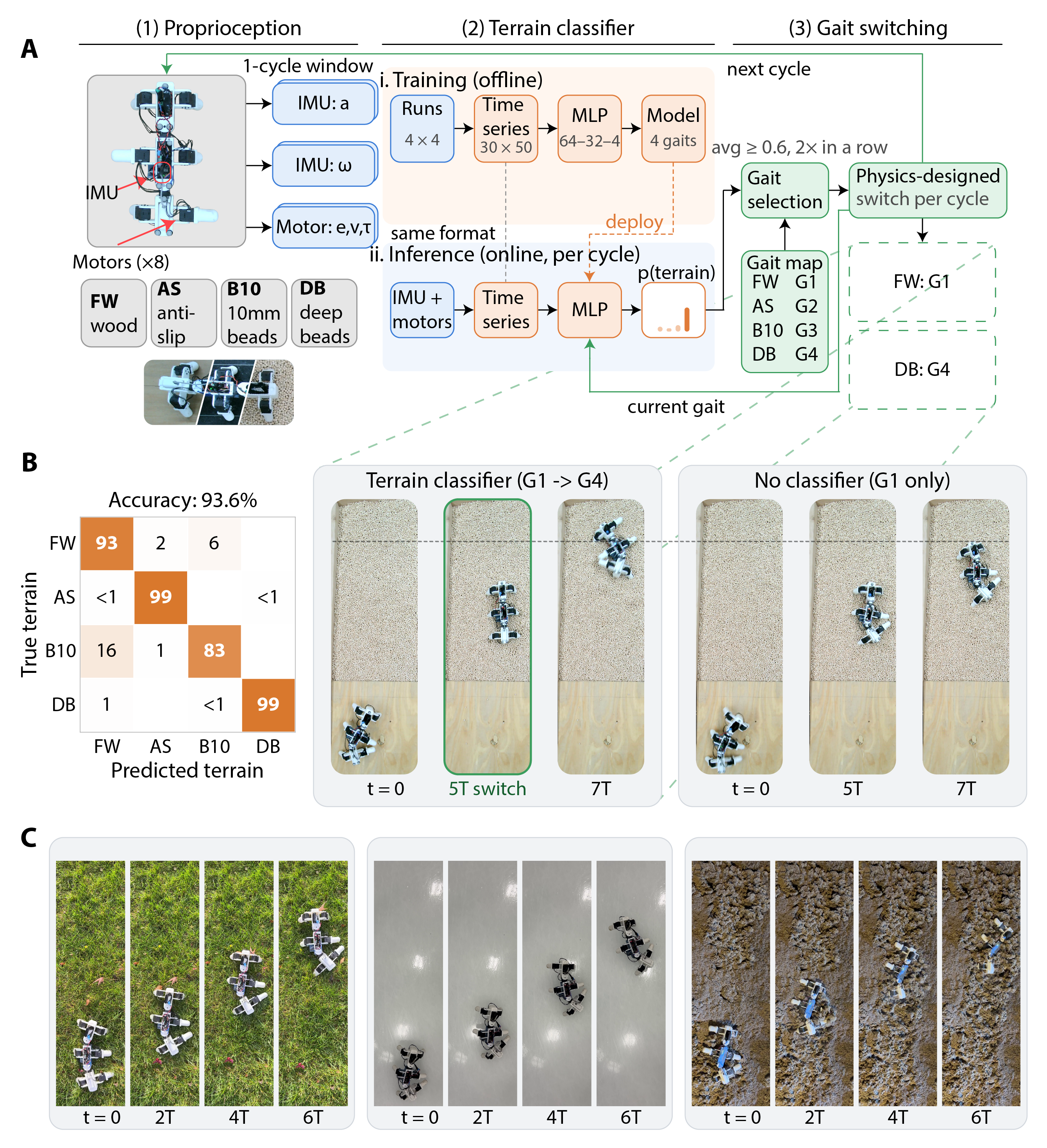}

	\caption{\textbf{Proprioceptive terrain classification.}
	(\textbf{A}) Controller pipeline.
	(1) The robot records IMU acceleration and angular rate, together with motor tracking error, velocity, and load from all eight motors, over one gait cycle.
	(2) A multilayer perceptron, trained offline on labeled runs from four terrain classes (flat wood (FW), anti-slip mat (AS), 10~mm beads (B10), and deep beads (DB)), takes the recorded cycle and the identity of the current gait as input and estimates terrain probabilities every cycle.
	(3) When the probability averaged over two cycles is at least 0.6 on two consecutive estimates, the controller switches at the next cycle boundary to the matching physics-designed gait (G1 to G4).
	Solid arrows, online every cycle; dashed arrows, offline training and deployment.
	(\textbf{B}) \textit{Left}: confusion matrix on recording sessions not used for training (802 gait cycles); values are the percentage of each true terrain predicted as each class. Overall accuracy was 93.6\%, and the classifier most often mistook 10~mm beads for flat wood (16\%).
    \textit{Middle} and \textit{right}: top-view snapshots depicting the transition from flat wood to deep beads at $t=0$, $5T$, and $7T$. Both robots (with and without the classifier) reached the beads in three cycles; the classifier switched gaits at $5T$. TAGS enables adaptation in changing environments.
	(\textbf{C}) Top-view snapshots at $t=0$, $2T$, $4T$, and $6T$. \textit{Left}: on grass. \textit{Middle}: on ice. \textit{Right}: in blown-in insulation.}
	\label{fig:8MachineLearning}
\end{figure}

To enable terrain-aware control without predictive simulation, we exploit the physics-designed gait library: because we have already identified effective gaits for each characterized substrate, adaptation reduces to identifying the current substrate. We therefore created TAGS (terrain-aware gait switching), a framework that classifies the terrain online and switches to the matching library gait. It uses a multilayer perceptron~\cite{rumelhart1986learning} that takes one gait cycle of proprioceptive time series as input: inertial measurement unit (IMU) acceleration and angular rate, plus tracking error, velocity, and load from all eight motors (30 channels $\times$ 50 time steps), with the identity of the current gait as an additional input. We trained the network offline on labeled runs from four terrain classes (flat wood, anti-slip mat, 10~mm beads, and beads deeper than 10~mm) (Fig.~\ref{fig:8MachineLearning}A). On held-out recording sessions, it achieved 93.6\% accuracy (Fig.~\ref{fig:8MachineLearning}B). Every cycle, TAGS estimates terrain probabilities, and when the two-cycle average is at least 0.6 on two consecutive estimates, the robot switches at the next cycle boundary to the corresponding physics-designed gait. Here, G1 to G4 denote the library gaits for flat wood, the anti-slip mat, 10~mm beads, and deep beads, respectively. During a transition from flat wood to 40~mm of beads, the robot switched from gait G1 to G4 within 2~cycles of reaching the beads (Fig.~\ref{fig:8MachineLearning}B).

We further evaluated the physics-designed gaits outside the laboratory on previously unseen terrains, including grass, ice, and blown-in insulation (Fig.~\ref{fig:8MachineLearning}C). Residential attics impose an estimated robot weight limit of approximately 10~kg and contain layers of insulation up to 20~cm deep, which deform and accumulate around the robot during locomotion. Despite substantial differences from the laboratory substrates, our framework enabled agile locomotion on all tested terrains, often outperforming the conventional baseline (see movie S1). 

\section*{Discussion}

Our results demonstrate that the diminishing returns (in speed) commonly observed in multi-legged robots are not necessarily an intrinsic consequence of adding legs but can instead arise from the coordination constraints imposed by conventional control templates. Across robots with four to ten legs, our physics-designed gaits increased speed substantially with leg number, whereas symmetric gaits showed diminishing gains and approached saturation. Systematic perturbations of the 10-legged gait showed that this advantage arises from the coordinated regulation of contralateral and ipsilateral asymmetries. Applied to a hexapod, the framework identified high-performing gaits across challenging environments without predictive models of robot--terrain interaction. It enabled a small-scale robot to achieve agile locomotion across previously unknown terrains, including ice, dusty mine floors, grass, and blown-in attic insulation. Combined with learning, it also enabled adaptive gait selection in the laboratory, and we believe this approach could be applied in the field. These gaits came from a physics-based framework that recasts contact-rich locomotion as a graph optimization problem and solves it efficiently via the ground-state duality between Potts and Ising spin models, using only brief physical experiments on individual contact configurations. 

Beyond gait optimization, our framework provides insights into the functional roles of individual legs across substrates, distinguishing legs that require active coordination from those that can serve as passive supports or be removed altogether without compromising locomotion performance. For example, starting from a conventional quadruped, we can quantify the functional benefits of adding two legs to form a hexapod across different environments. Conversely, starting from a hexapod, we can identify which legs can be deactivated or removed with minimal impact on locomotion performance. Specifically, on flat wood, the front-left (FL) and hind-left (HL) legs can be replaced with non-actuated rigid appendages without compromising locomotion performance, whereas on shallow granular media, the middle-left (ML) and hind-right (HR) legs can be removed altogether. These two configurations can be viewed as distinct, unconventional quadrupedal architectures, each possessing four actively controlled legs but specialized for different environments. Thus, rather than prescribing a symmetric morphology a priori, one can derive task- and environment-specific morphologies by evaluating the contribution of each appendage. This perspective is particularly relevant to modular and morphing robots~\cite{liang2025decoding,baines2024robots}, whose changing morphologies alter the available coordination strategies. A predictive framework that quantifies the benefits of adding or removing individual modules could help determine when such changes improve performance.

Our framework also offers a systematic route to new control principles for robots with redundant appendages. Over the past two decades, biological inspiration has provided valuable principles for controlling robots with many degrees of freedom~\cite{ramdya2023neuromechanics}. Yet animals operate under biological constraints that need not apply to engineered systems. An important question for bio-inspired robotics is therefore when to move beyond biological templates and how to systematically discover alternatives. Our spin model formulation begins to address this question by identifying coordination principles beyond conventional symmetry. We envision this approach informing the design and control of multi-legged robots, much as studies of horse gaits and human movement have informed quadrupedal and bipedal robotics~\cite{hildebrand1965symmetrical,taylor2021learning}. 
For example, contralateral and ipsilateral asymmetry modulation could facilitate multi-legged gait transitions, analogous to the transitions among walking, trotting, and galloping in quadrupedal locomotion.
More broadly, our results offer a robotic realization of the physics principle that ``more is different''~\cite{anderson}. 

Lastly, our framework offers a pathway to addressing data scarcity in robot learning. Goldberg recently argued, in the context of the ``100,000-year data gap'' in robotics, that combining ``good old-fashioned engineering'' with data-driven methods could let robots collect data while performing useful tasks~\cite{goldberg2025good}. However, deploying robots in unexplored environments presents a fundamental bootstrapping problem: effective locomotion learning requires a high volume of interaction data, yet such systems must already possess effective locomotion strategies to collect data. This problem is complicated further as robot sizes approach the characteristic length scales of the surrounding environment.

The proposed framework addresses this complex environment-interaction challenge by exploiting physical principles to identify initial locomotion controllers from a limited number of experiments. This approach requires neither extensive training data nor predictive simulations of robot--terrain interactions. Physics-designed controllers can subsequently serve as initial policies that enable robots to explore unfamiliar environments, perform useful tasks, and accumulate interaction data. Such data can be leveraged to further refine locomotion controllers through learning. For example, our current framework optimizes contact sequences under prescribed body kinematics, leaving additional kinematic parameters, such as the amplitude and spatial frequency of body undulation, to be further optimized through reinforcement learning. The torque limits of multi-legged robots should also be considered. In future work, we seek to establish a closed-loop integration of physics-designed control and data-driven learning. Physics provides the initial locomotor capabilities necessary for data collection, and learning improves and adapts these capabilities as the robot interacts with its environment. We envision this integration as a promising pathway toward autonomous small-scale robots capable of operating in complex and previously unexplored environments.

\section*{Materials and Methods}
\noindent

\subsection*{Robophysical experiments}
We consider a simple model of a hexapod robot with two body-bending joints ($\alpha_1$ and $\alpha_2$) and six legs, each with a binary contact state (stance or swing). To extend our analysis to robots of different morphologies, we remove or add segments to the hexapod. We define a module as one body joint together with the body span between consecutive leg pairs, with a length of 15.5~cm. A quadruped is therefore a single module, a hexapod is two modules, and so on, with the 8- and 10-legged robots built by adding symmetric segments, each containing a body link and two legs, attached in a linear order. Robot hardware is described in Supplementary Methods S1. In-lab physical experiments were recorded with six Vicon Vero 2.2 infrared cameras at 100~Hz. Displacement was calculated from the average body frame of the rigid body links, and displacement per cycle as the final displacement divided by the number of cycles completed. Displacements were normalized by body length (BL), defined as the measured distance between the first and last contact points with the robot lying completely straight. Body pitch was calculated from the pitch between the front and rear body frames, and foot slip was defined as stance-foot displacement relative to the ground per cycle, measured with Vicon markers attached to the legs (see Supplementary Methods S7).

Robot body undulation follows conventional traveling-wave kinematics, $\alpha_i(t) =A\sin\left(\phi + \frac{\pi k (i-1)}{N-2}\right)$, where $\alpha_i(t)$ is the angle of the $i$-th body joint from the front at time $t$, $N$ is the number of leg pairs, $\phi=\omega t$ is the gait phase, and $k$ is the spatial frequency ($k=1$); $\omega=2\pi/T$ for a gait period $T$. This gives a phase difference between adjacent body joints of $90^\circ$ for the 8-legged robot and $60^\circ$ for the 10-legged robot. The hexapod instead used a phase difference of $90^\circ$ between its two body joints, and the 4-legged robot has a single body joint. The joint amplitude $A$ was set to $7\pi/24$~rad ($52.5^\circ$), the maximum range of motion without collisions between legs and segments. Gait phase was discretized into $50$ bins per cycle, with zero phase defined where $\alpha_1=0$ and is increasing. 

Random gait trials for the hexapod followed the prescribed traveling-wave kinematics, with one three-cycle trial per randomly generated gait ($n=100$) at 1~Hz. Robots with 4, 6, 8, and 10 legs were compared on the same flat surface, with edge weights measured separately for each morphology. Edge weights were measured at 1~Hz for all robots. Each gait was tested in four trials with a gait period of $1.5$~s. Each trial had five cycles for the 4- and 6-legged robots and four for the 8- and 10-legged robots. The symmetric gait uses the same body wave as the physics-designed gait, with left and right legs in anti-phase and a duty factor of $0.76$. The extended-quadruped gait uses a fixed phase increment of $\pi k$ between segments for both body undulation and leg contact with a duty factor of $2/3$. Hexapod experiments across substrates followed the same protocol as the scaling experiments, except that each trial had five cycles at 1~Hz. Each gait was tested in four trials unless noted in the caption. On each substrate, we compared the physics-designed gait with the extended-quadruped gait and, across bead depths, with the reinforcement learning policy. Substrates and friction are described in Supplementary Methods S2, contact libraries in S4, simulations in S5, edge-weight measurements in S6, and gait optimization in Supplementary Text S12.

\subsection*{TAGS: Terrain-aware gait switching}
Terrain classification used proprioceptive signals recorded over one gait cycle (1.0~s, 50 control steps of 20~ms). An inertial measurement unit (IMU) mounted on the middle body segment beside the onboard computer recorded three-axis acceleration and angular rate (six channels) at approximately 100~Hz without additional filtering; signals were resampled onto the control-step times. At each control step we also read the tracking error, velocity, and load of all eight motors (six leg, two body-joint), giving 24 channels. Each cycle was therefore a 30-channel $\times$ 50-step time series, standardized per channel using the training mean and standard deviation. We trained a multilayer perceptron (MLP)~\cite{rumelhart1986learning} on the flattened time series (1,500 values) together with an indicator of the current gait, with two hidden layers of 64 and 32 units (ReLU) and a four-class softmax output (flat wood, anti-slip mat, 10~mm beads, and beads deeper than 10~mm). Training used 686 cycles from 150 labeled runs recorded across three days, with every pair of gait and terrain equally likely to be drawn and regularization by weight decay, dropout, input noise, and label smoothing. We evaluated generalization to new recording sessions by training a network on one of the two main recording days and testing it on the other, and vice versa; the terrain was identified correctly in 93.6\% of the 802 test cycles (Fig.~\ref{fig:8MachineLearning}). The deployed network was trained on the full three-day dataset. During deployment, the MLP ran on the onboard computer and averaged the estimated class probabilities over the two most recent cycles. The robot switched gaits at the next cycle boundary only when a new terrain reached an averaged probability of at least 0.6 on two consecutive estimates, and otherwise retained the current gait (Supplementary Methods S9).

\subsection*{Reinforcement Learning}
We performed deep reinforcement learning in Isaac Lab~\cite{mittal2025isaaclab}. To match the proposed pipeline, the policy outputs only a 6-bit contact vector (one bit per leg; 64 discrete actions), where each bit commands a leg to stance or swing. The policy lifts its legs $41.3^\circ$ above stance, lower than the $76.8^\circ$ of the other gaits. The two body joints are not learned; they follow the same fixed sinusoidal traveling wave as the physics-designed gaits, so the policy learns only when each leg touches down and lifts relative to the body undulation. The policy runs at 50~Hz (physics at 200~Hz) and receives a 32-dimensional observation vector: IMU angular velocity (3), projected gravity (3), the goal pose in the robot's body frame (4), joint positions (8) and velocities (8), and the previous leg action (6). Rather than tracking a commanded velocity, the policy is rewarded for reaching a target position ahead of it as quickly as possible. The goal distance is increased from 0.5 to 2.0~m through a success-gated curriculum, and otherwise standard auxiliary rewards promote policy stability (see Supplementary Methods S8). We selected this approach because, like the proposed optimization, it maximizes forward displacement by optimizing contact patterns. The policy was trained with a double deep Q-network (DDQN; reward weights and hyperparameters in Supplementary Methods S8)~\cite{vanhasselt2016deep} and exported to ONNX to run on the robot.

On the physical robot, the policy runs at 50~Hz on the onboard computer, with the goal command built in the same body-frame format as in training. The robot has no external localization (e.g., motion capture or GPS), so its pose is estimated by dead reckoning: heading from the integrated IMU yaw rate and forward position from an assumed constant walking speed. For continuous walking, a ``receding'' goal is held at a fixed lookahead distance in front of the estimated pose (see Supplementary Methods S8). 

\subsection*{Field deployment}
The hexapod was tested in unstructured environments (blown-in insulation, grass, ice, and a limestone mine). These tests provide qualitative evidence that the approach can design gaits for difficult-to-characterize terrains; no quantitative trials were conducted. Field videos, including overhead footage, were recorded with a handheld iPhone camera without tripods or rigid mounts (see movie S1). Insulation tests were conducted in a Penn State residence hall attic filled with Greenfiber cellulose blown-in insulation approximately 20~cm deep; each gait test used a new area. Gaits were also tested on grass outside the lab, on ice at the Pegula Ice Arena, and in different sections of the Graymont limestone mine.

\subsection*{Statistical analysis}
Experimental data are presented as mean $\pm$ SD (error bars or shaded areas) from four trials ($n=4$), unless otherwise noted. The trend in Fig.~\ref{fig:2RandomGaitScaling}C (right) was tested with a two-sided t-test on the slope of an ordinary least-squares regression through the origin of maximum displacement on the number of legs ($n = 6$, $df = 5$). The fitted slope was $0.375$ module lengths per cycle per leg (95\% CI, $0.33$ to $0.42$; $R^2 = 0.93$, computed about the mean; $p = 2.7\times10^{-6}$). For Fig.~\ref{fig:2RandomGaitScaling}B (right), 95\% confidence intervals on $\sigma(N)$ were obtained by bootstrap resampling, with replacement, of the 5,000 simulated displacements for each morphology ($1,000$ resamples, percentile method). For Fig.~\ref{fig:6GaitScaling}, C and D, comparisons within each duty factor used two-sided, unpaired Student's t-tests ($n = 4$ trials per condition), assuming equal variance because phase shift was not expected to affect trial-to-trial variability. $^{*}p < 0.05$, $^{**}p < 0.01$, $^{***}p < 0.001$.

\clearpage

\bibliography{ising-bot_maintext}
\bibliographystyle{sciencemag}

\section*{Acknowledgments}
Thank you to Rohan Yitta, who helped with robot development and testing. We used Claude (Anthropic; Claude Opus and Claude Sonnet models, versions 5.5 and 5.6) and ChatGPT (OpenAI; GPT-6.2 Sol) to help draft and edit the manuscript and Supplementary Materials. The authors reviewed and edited this material and take full responsibility for the content of the paper.
\paragraph*{Funding:}
No external funding supported this research.
\paragraph*{Competing interests:}
There are no competing interests to declare.
\paragraph*{Data, code and materials availability:}

Data will be deposited in a non-profit online data repository upon publication. Source code for plotting and control will be made available on Github upon publication.
No physical materials were generated in this work.

\subsection*{Supplementary materials}
Supplementary materials will be available with the published version.\\
Supplementary Materials and Methods\\
Supplementary Text\\
Figs. S1 to S9\\
Tables S1 to S8\\
%References \textit{(62--\arabic{enumiv})}\\
Movie S1\\
Data S1

\end{document}